# A crash dataset of vehicles using L2+ driver assistance: time series and scene semantics

Yijun Zhang[a,b,c,d], Hui Zhang[a,c,*1], James Haworth[e], Zhenfeng Ma[a,b,c], Zhen Gu[a,b,c], Yitai Cheng[e], and Kai Tian[a,c,d,*2]

[a] Intelligent Transportation Systems Research Center, Wuhan University of Technology, Wuhan 430063, China
[b] School of Transportation and Logistics Engineering, Wuhan University of Technology, Wuhan 430063, China
[c] Engineering Research Center of Transportation Information and Safety, Ministry of Education, Wuhan 430063, China
[d] National Engineering Research Center for Road Traffic Safety Control Technology
[e] SpaceTimeLab, Department of Civil, Environmental and Geomatic Engineering, University College London, London, UK

Corresponding authors [*1] Hui Zhang (zhanghuiits@whut.edu.cn) [*2] Kai Tian (kaitian93@whut.edu.cn)

## Abstract

The growing use of L2+ driver assistance systems has raised concerns about system performance and driver supervision during crashes. Limited access to vehicle data makes it difficult to reconstruct human–machine interactions before impact. This study presents a structured dataset of 326 real-world assisted-driving crashes collected from dashcam videos shared on social media. To our knowledge, this is the first crash dataset to provide vehicle motion time series and driver assistance status extracted directly from vehicle displays and aligned to first impact. Object detection and optical character recognition (OCR) methods were used to extract speed, driving mode and pedal states frame by frame. Speed readings came directly from the vehicle display without estimation from video footage. A large multimodal model extracted 15 scene semantics fields. The dataset contains 24,269 frame-level records, including automatic emergency braking status for 80 cases. Two researchers independently verified all records. The dataset supports risk modelling, human–machine interaction analysis and crash reconstruction validation.

## 1 Background & Summary

Advanced driver assistance systems (ADAS) are increasingly common in passenger cars, particularly in China. Under SAE J3016, a Level 2 (L2) system controls both steering and speed. The driver must monitor the road and supervise the system. At Level 3 (L3), the system performs the entire dynamic driving task within its operational design domain. The user must be ready to respond to a request to take over[1]. The informal term “L2+” describes advanced L2 systems that still require continuous driver supervision. These systems can reduce the workload of following traffic, keeping to a lane, changing lanes and negotiating motorway ramps. In July 2026, China’s Ministry of Industry and Information Technology reported that 70% of new passenger cars sold in China since the start of the year had combined steering and speed assistance. More than 30% had navigation on autopilot (NOA) functions[2].

By 15 May 2022, the US National Highway Traffic Safety Administration (NHTSA) had received reports of 392 crashes involving L2 driver assistance[3]. In a separate investigation of 16 Tesla crashes involving emergency response or road maintenance vehicles, NHTSA found that Autopilot disengaged less than one second before first impact on average[4]. A record of driving mode at impact alone can therefore miss earlier system involvement. Studies of driver intervention and transfers of control[5–7] require information on when assistance ended and when the driver acted.

After a crash, drivers and manufacturers may disagree about how the system performed and whether the driver intervened in time. In China, both driver conduct and possible vehicle defects are relevant to liability[8]. Investigators can use scene evidence, vehicle damage, video footage and event data recorder (EDR) readings to reconstruct a crash. However, recording capabilities, restrictions on access to manufacturer data and privacy safeguards can limit access to continuous records of driving mode, driver inputs and vehicle motion.

Built-in dashcams offer another source of evidence. Some vehicles record several views of the road and display speed, driving mode and pedal states alongside the footage[9]. Some videos also show the status of automatic emergency braking (AEB). The on-screen display (OSD) links these readings to the road scene in each frame. Videos shared on social media provide access to such records from real-world crashes.

In the United States, NHTSA’s Crash Investigation Sampling System (CISS), Crash Report Sampling System and Fatality Analysis Reporting System document crash circumstances and injury outcomes[10–12]. CISS also includes EDR data when available. NHTSA’s Standing General Order (SGO) covers certain crashes involving L2 driver assistance or automated driving systems[13]. Sinha et al. compiled crash and disengagement reports from California. Such reports support comparisons of crash types[14–17] and analyses of the events leading to a crash[18–20]. Hwang et al. used a driving simulator to study how distracted drivers resumed control during L2 driving automation. The SAVeD dataset covers crashes and near misses captured in videos shared on social media[21]. Table 1 compares these sources with the present dataset.

**Table 1. Comparison of datasets for research on driver assistance and driving automation.**

| Dataset | Data source | Real crashes | Scene semantics | Speed | Assistance status | Pedal states | AEB | Aligned to first impact |
| --- | --- | --- | --- | --- | --- | --- | --- | --- |
| NHTSA CISS[10] | Crash investigations and EDRs | Y | Y | P | P | P | P | P |
| NHTSA SGO[13] | Reports from manufacturers and operators | Y | Y | – | P | – | – | – |
| Sinha et al.[14] | Crash and disengagement reports | Y | Y | – | P | – | – | – |
| Hwang et al.[5] | Driving simulator | – | P | Y | Y | Y | – | – |
| SAVeD[21] | Social media videos | Y | Y | – | P | – | – | – |
| **This study** | **Dashcam videos with an OSD** | **Y** | **Y** | **Y** | **Y** | **Y** | **P** | **Y** |

Y, available. P, available for some cases or only at event level. A dash indicates that the public documentation does not describe a standardised field. Speed, assistance status, pedal states and AEB refer to time series. AEB status was readable in 80 cases in this study.

Few public datasets link real-world crash scenes to continuous records of both vehicle motion and driver assistance status. Researchers use dashcam footage to detect unusual events and study driver attention[22–24]. They can also estimate vehicle trajectories and speed from the road view[25–27]. Datasets such as BDD100K support road scene perception[28]. The road view alone, however, rarely reveals the order in which driver assistance disengaged, the driver pressed a pedal and AEB activated.

This dataset draws on dashcam videos shared on social media. It covers 326 crashes in which a driver assistance function was active at some point before first impact. A large multimodal model[29] extracted 15 scene semantics fields from the road view. Object detection and optical character recognition (OCR) captured the displayed speed, driving mode, accelerator and brake pedal states and, where available, AEB status. Two reviewers independently checked all records. The vehicle motion time series comprise 24,269 frame-level records aligned to the first impact involving the vehicle carrying the dashcam (the ego vehicle).

To our knowledge, this is the first public dataset to link real-world crash scenes to frame-level records of speed, driving mode and pedal states read directly from the vehicle display and aligned to first impact. Researchers can use these data to compare crash scenarios, study the timing of driver intervention and assistance exit, model collision risk and validate crash reconstructions.

# 2 Methods

The dataset was constructed in four stages: video collection and screening, video preprocessing and alignment, data extraction, and manual verification (Figure 1). Publicly available dashcam videos of crashes involving driver assistance were collected and manually screened. Each video was preprocessed and aligned to the first impact frame. A large multimodal model extracted scene semantics from the road view, while object detection and optical character recognition (OCR) extracted vehicle motion time series from the on-screen display (OSD). After manual verification, the two types of data were linked by a unique case ID.

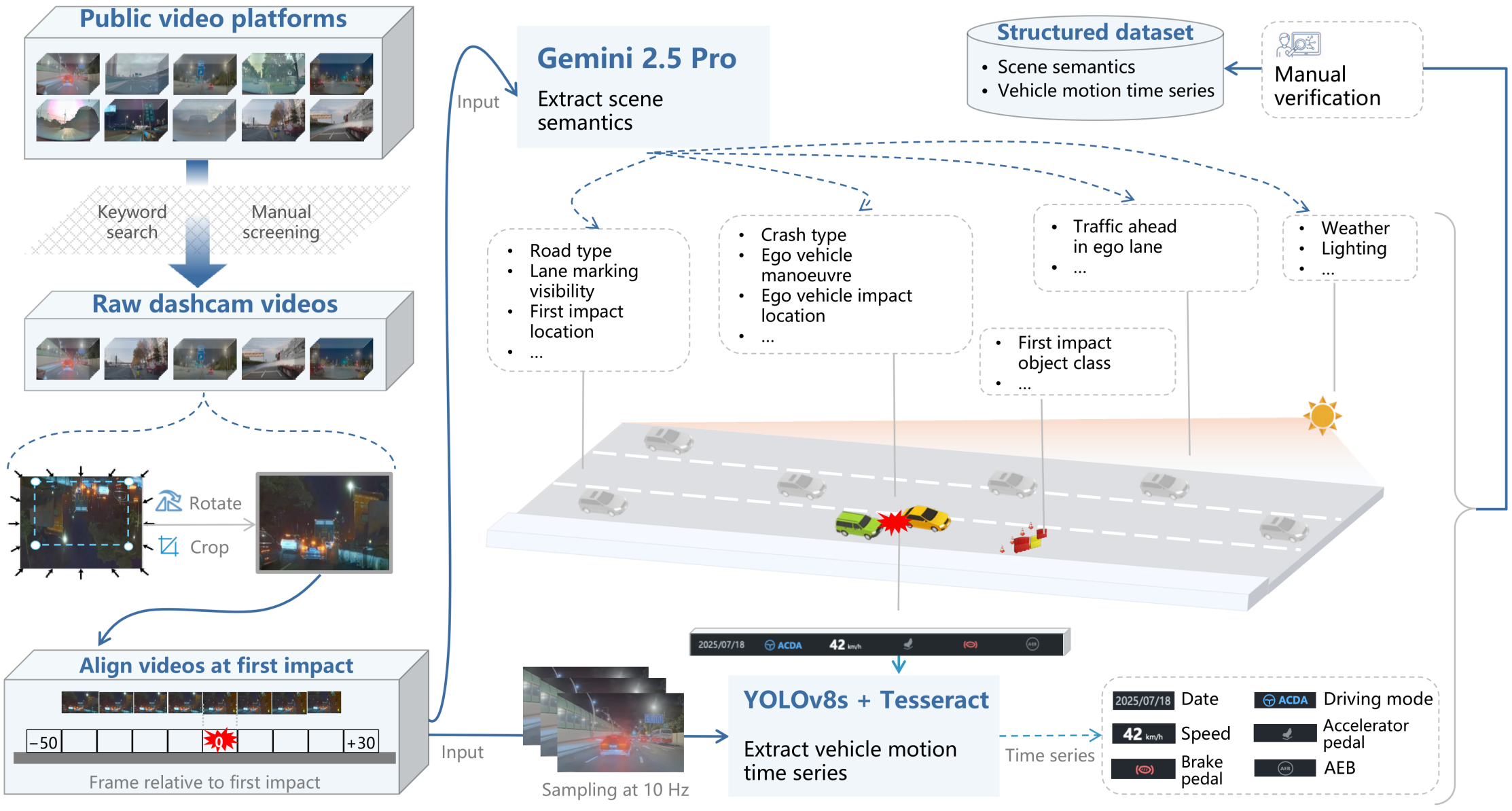

**Figure 1. Workflow for building the dataset.**

## 2.1 Data sources and case selection

### 2.1.1 Video sources and search strategy

Crash videos were collected from major Chinese social media platforms. The search covered both existing videos and newly published content. Each search query combined two groups of keywords (Figure 2). The first group included driver assistance functions and their abbreviations, such as navigation-assisted driving, NOA, NGP and NCA, among others. The second group included safety-related events, such as rear-end collisions, barrier collisions, takeover failures and sudden disengagements.

Potential cases were initially screened based on post titles, descriptions and video content. The crash sequence and the OSD were then manually reviewed. Search terms were used solely to identify potential cases. Whether a driver assistance function had been active before first impact was determined directly from the OSD.

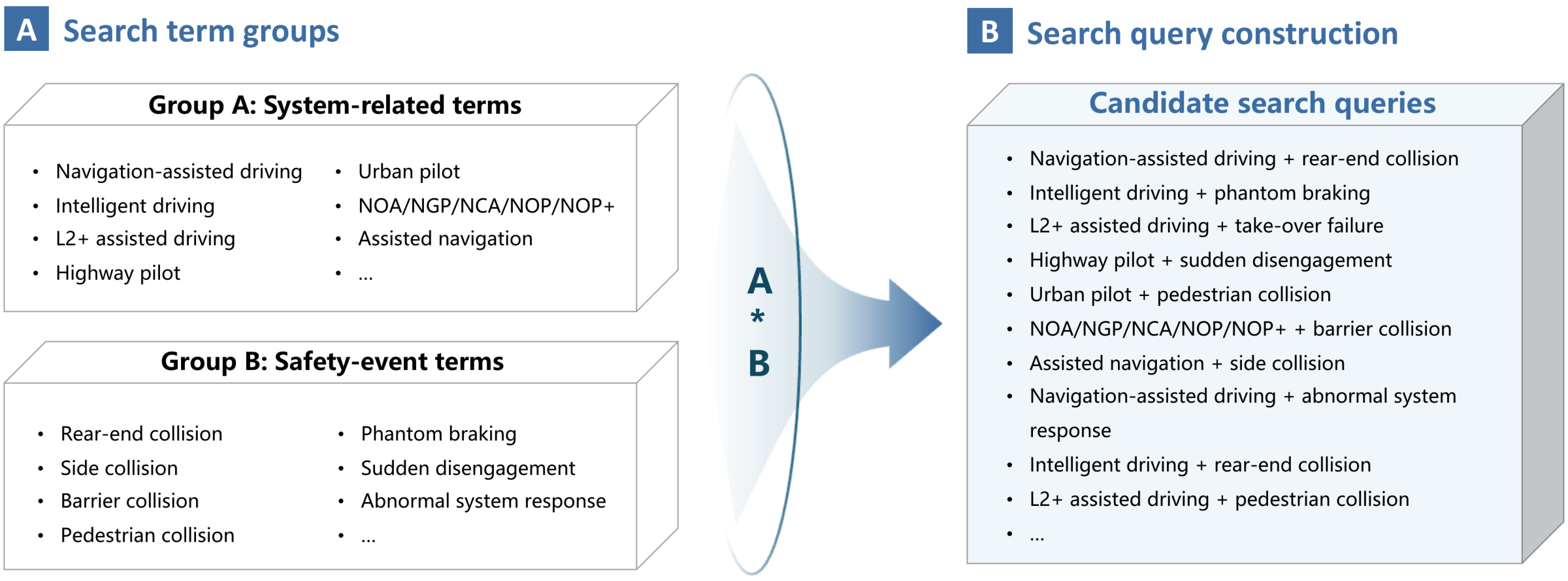

**Figure 2. Examples of search queries combining driver assistance functions and crash events.**

### 2.1.2 Inclusion criteria and duplicate removal

Cases were selected according to the criteria listed in Table 2. Each case required clear physical contact and at least one frame showing an active driver assistance function before first impact. Cases in which the system disengaged before impact were also included. Multiple videos of the same crash were identified by comparing the road scene, first impact object and crash sequence. Only one record was retained for each crash.

**Table 2. Criteria for selecting crashes involving driver assistance.**

| Criterion | Decision rule |
| --- | --- |
| Physical contact | The ego vehicle must make visible contact with another road user, a road facility or an object. Exclude warnings, evasive manoeuvres, takeovers and AEB interventions without contact. |
| Driver assistance | At least one frame before first impact must show an active driver assistance function. A post description or the presence of a function on the vehicle is insufficient. |
| First impact | The first impact object and frame must be identifiable. In a crash with several vehicles or impacts, use the first contact involving the ego vehicle. |
| Road view | Consecutive frames before first impact must show the road environment and how both parties moved. Apply the field rules when individual details are unclear. |
| OSD readability | Speed, accelerator pedal state, brake pedal state and driving mode must be readable frame by frame. Record AEB status only when it is readable. |
| Clip continuity | Exclude videos if edits, gaps, obstructions, glare or blur prevent identification of the first impact frame or key vehicle states. |
| Duplicate cases | Compare the road scene, first impact object and crash sequence. Count different views, edits and reposts of the same crash only once. |

### 2.1.3 Ethics and privacy

This study used publicly available videos and involved no participant recruitment, intervention or direct contact with video uploaders. To protect privacy, the released dataset contains only de-identified structured records. Original videos, audio, images, post links, uploader information, user comments, precise locations and specific vehicle models are excluded. Each crash is assigned an anonymous case ID. Crash dates are reported only by year and month (YYYY-MM).

## 2.2 Video processing and data extraction

### 2.2.1 Video preprocessing

Video preprocessing included trimming irrelevant footage, correcting video orientation and removing black borders. The continuous road view and the complete status bar were preserved. Perspective correction was applied to videos recorded from a screen using a mobile phone. For each vehicle brand, the display regions for speed, driving mode, pedal states and AEB status were identified. The meaning of each icon under different operating states was also verified.

### 2.2.2 Frame sampling and identification of first impact

Videos were sampled at a nominal rate of 10 Hz, corresponding to a sampling interval of 0.1 s. The number of sampled frames per second was checked against both the video playback time and the vehicle clock. Videos with accelerated or slowed playback were resampled using the vehicle clock as the time reference. When fewer than 10 frames were available per second, all available frames were retained.

The first impact frame ($t_0$) was manually identified as the earliest sampled frame showing physical contact between the ego vehicle and another road user or object. The latter was designated as the first impact object. For crashes involving multiple vehicles or successive impacts, only the first contact involving the ego vehicle was used as the reference. The temporal precision of this identification was limited by the sampling interval.

The first impact frame ($t_0$) was assigned a relative frame number of 0. Up to 50 frames before and 30 frames after first impact were retained, resulting in a maximum of 81 frames per case. When fewer frames were available, all available frames were retained. Frames were numbered sequentially relative to $t_0$, with negative values indicating pre-impact frames and positive values indicating post-impact frames.

### 2.2.3 Extraction of vehicle motion time series

Vehicle motion time series were extracted directly from the OSD using object detection and optical character recognition (OCR). YOLOv8s was used to detect pedal and AEB status icons, while Tesseract OCR was used to extract vehicle speed and driving mode. Figure 3 illustrates the status bar and the meaning of each icon. It also compares the raw recognition rate with inter-reviewer agreement for each field.

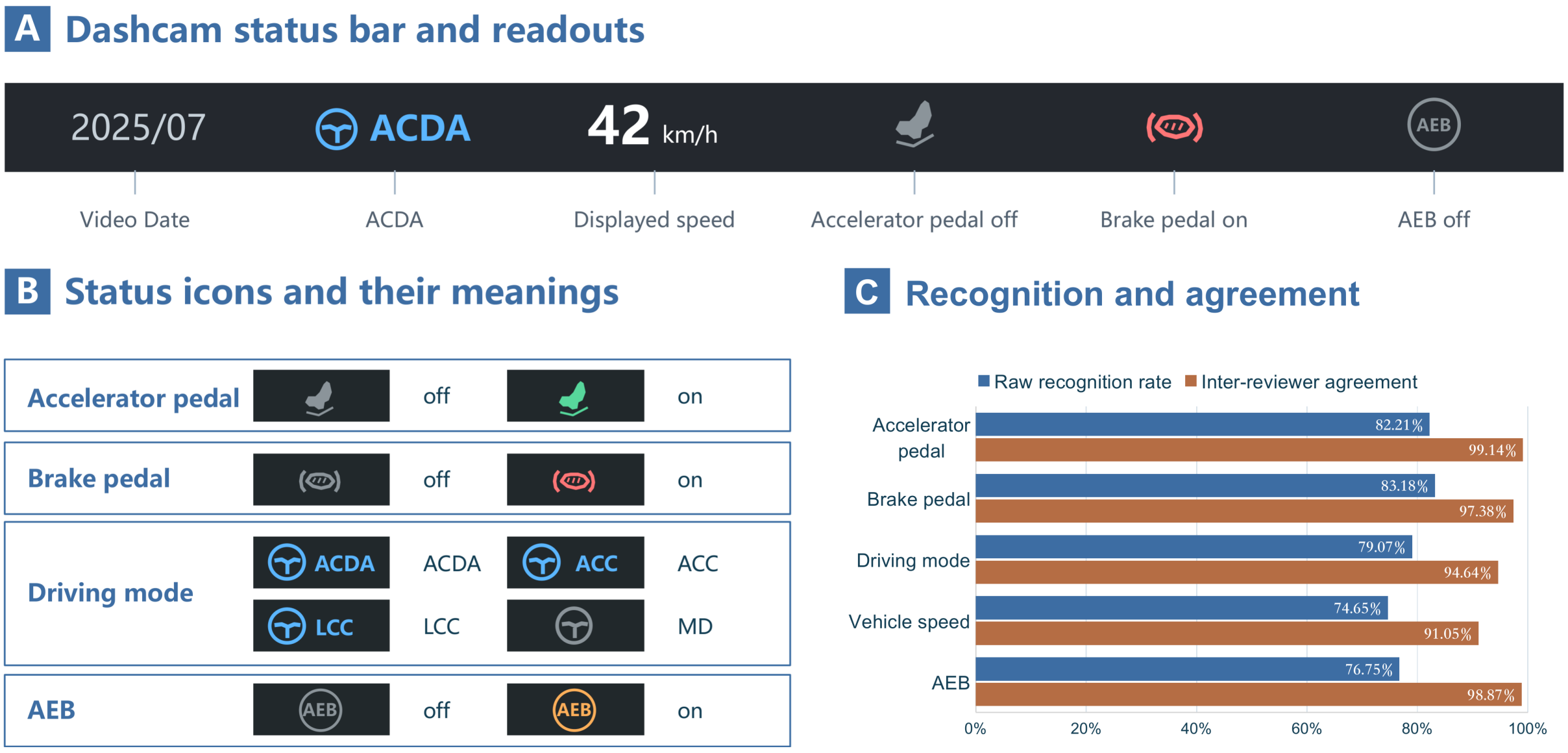

**Figure 3. Dashcam status bar, status icons and frame-level validation.**

(A) Status bar and readouts. (B) Status icons and their meanings. (C) Raw recognition rate (blue) and inter-reviewer agreement (orange). The first measure compares the raw output with the final manually verified records. The second compares the two reviewers’ independent readings before joint review.

#### (1) Detection of pedal and AEB icons

Following the method proposed by Ma et al.30, separate YOLOv8s models were trained for different vehicle brands to account for variations in status bar layouts and icon designs. Detection was restricted to predefined regions of interest (ROIs) within the status bar. Accelerator pedal, brake pedal and AEB states were classified as ON or OFF based on the type and visual appearance of each icon. For vehicles without an AEB status icon on the display, the AEB status was recorded as N/A.

The training dataset reported by Ma et al.30 contained approximately 1,200 key frames covering various lighting conditions, reflections, compression noise and partial occlusion. The images were divided into training, validation and test sets in a 7:2:1 ratio. The model was trained for 100 epochs with an input resolution of 640 × 640 pixels, a batch size of 16 and an initial learning rate of 0.01. The reported precision, recall, mAP50 and mAP50–95 were 99.7%, 99.8%, 99.3% and 64.1%, respectively. The frame-level recognition performance on the present dataset is reported in Section 4.1.2.

#### (2) Recognition of speed and driving mode

Tesseract OCR was applied to the predefined ROIs for speed and driving mode in each sampled frame. For speed recognition, the character set was restricted to digits 0–9, and the extracted values were recorded in km/h. For driving mode recognition, the recognised text was matched against a predefined list of mode labels for each vehicle brand and cross-checked with the corresponding status icons.

To protect privacy and avoid identifying vehicle brands, brand-specific names for L2+ navigation-assisted driving functions were replaced with a common code (ACDA). The remaining driving modes were classified as adaptive cruise control (ACC), lane centring control (LCC), lane keeping assist (LKA), automated valet parking (AVP) and manual driving (MD).

### 2.2.4 Extraction of scene semantics

Gemini 2.5 Pro, a large multimodal model, was used to extract scene semantics from the sampled video frames. For each crash, the model analysed consecutive frames in chronological order to capture the spatial and temporal context before and after first impact. A total of 15 scene semantics fields were extracted and organised into four groups (Table 3). In addition, human reviewers provided free-text notes to describe the crash sequence, interactions between road users and other relevant details not captured by the structured fields. Each crash was represented by a single record. Detailed field definitions and coding rules are provided in Table A1.

**Table 3. Scene semantics fields by group.**

| Group | Fields | Scene semantics fields |
| --- | --- | --- |
| Road and environmental conditions | 6 | Road type, First impact location, Lighting, Weather, Traffic ahead in ego lane, Lane marking visibility |
| Crash and impact characteristics | 2 | Crash type, Ego vehicle impact location |
| Ego vehicle manoeuvre and lane position | 3 | Ego vehicle manoeuvre, Ego lane at first frame, Ego lane at first impact |
| First impact object | 4 | First impact object class, First impact object name, Object speed state, Object manoeuvre |

A standardised prompt was designed to ensure consistent scene semantics extraction across all crash cases. The English translation of the original Chinese prompt is provided below.

> “You are an expert in analysing crashes involving driver assistance. Review all sampled frames of the same crash in chronological order. Compare the frames before and after first impact. Use the first physical contact between the ego vehicle and another road user or object as the reference point. Identify the road environment, crash type, pre-impact movements of the ego vehicle and the first impact object, and the first impact location on the ego vehicle. Record the lane position of the ego vehicle separately at the first sampled frame and at first impact. Complete the 15 scene semantics fields according to the definitions, order and coding rules in Table A1. Return one row per crash. Leave fields blank when the available visual information is insufficient, unless Table A1 specifies N/A.”

## 2.3 Manual verification and resolution of disagreements

Two trained researchers in transport engineering independently verified all extracted data against the original dashcam videos. Both reviewers received the same training and followed a standardised verification procedure. Each reviewer examined the scene semantics of all 326 crashes and the vehicle motion time series of all 24,269 frames, using the automatically extracted results as a reference.

For scene semantics, the reviewers verified all 15 fields according to the definitions and coding rules in Table A1. Particular attention was given to the first impact object, the first impact location on the ego vehicle and the pre-impact movements of both parties.

For the vehicle motion time series, each reviewer independently identified the first impact frame ($t_0$) and verified vehicle speed, driving mode, pedal states and AEB status frame by frame. Particular attention was given to changes in status icons and abrupt variations in speed. Adjacent frames were examined to identify state transitions and correct recognition errors.

Disagreements between the two reviewers were resolved through joint review of the original videos and the corresponding field definitions. Final values were determined by consensus. The independent records before joint review were used to calculate inter-reviewer agreement, while the final manually verified records served as the reference for evaluating the raw recognition rate. The evaluation methods and results are presented in Section 4.

# 3 Data Records

## 3.1 Dataset overview

The dataset comprises 326 real-world crashes involving driver assistance. The exact crash date was verified for 323 cases, ranging from June 2023 to May 2026. To protect privacy and reduce the risk of re-identification, only the year and month are provided in the released dataset. The remaining three cases were coded as N/A. Each case contains one scene semantics record and one vehicle motion time series. The vehicle motion time series contain a total of 24,269 frame-level records, ranging from 19 to 81 frames per case. A total of 193 cases (59.2%) contain the full 81 frames, while the remaining 133 cases (40.8%) contain fewer frames due to limited video availability before or after first impact. Figure 4 shows frame availability relative to first impact.

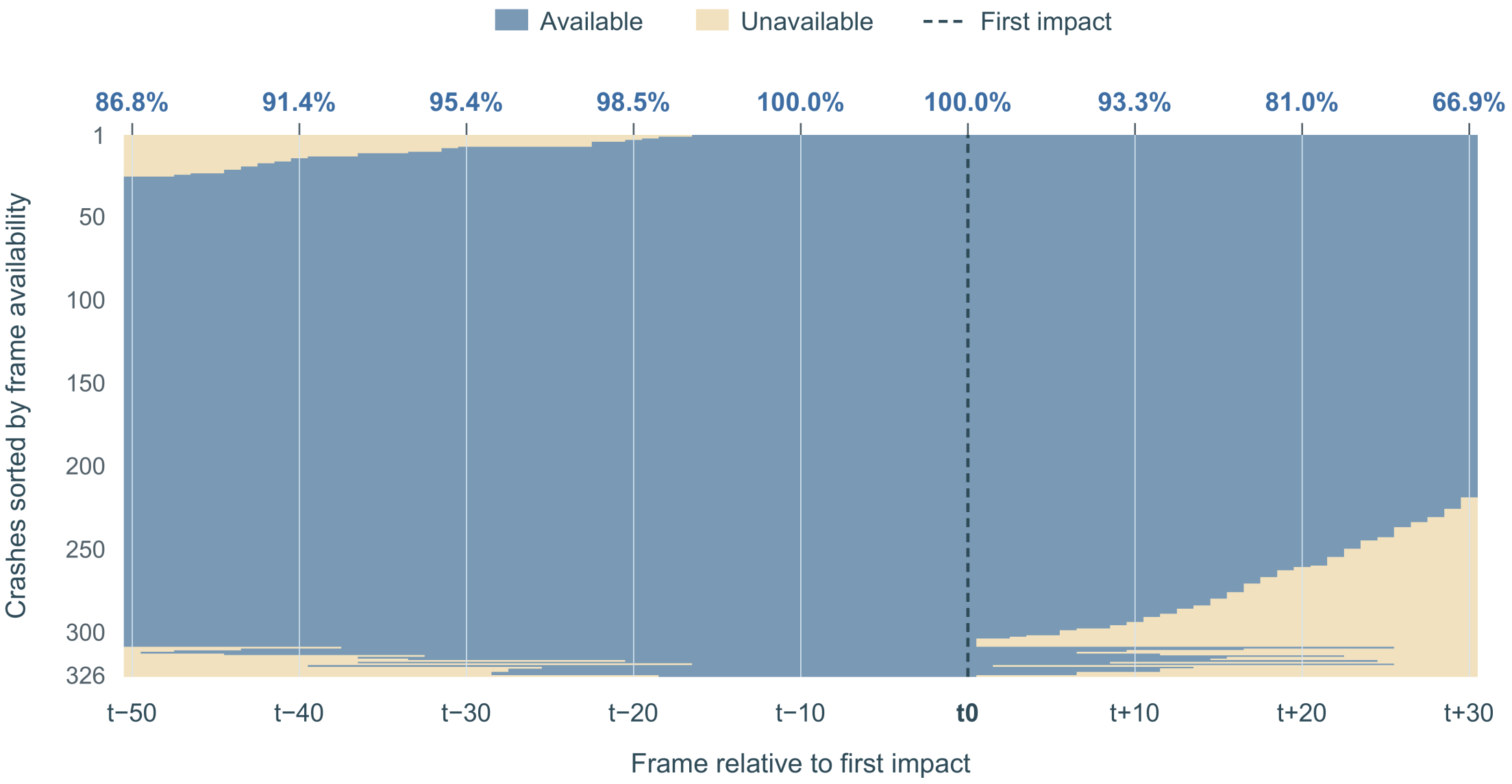

**Figure 4. Frame availability in the vehicle motion time series relative to first impact.**

Rows show crashes sorted by frame availability. Blue marks retained frames and pale gold marks missing frames. The dashed line marks first impact. Percentages use all 326 crashes as the denominator.

In 20 cases, two or more driver assistance functions were active in sequence before first impact. We reviewed all available pre-impact footage and counted each case once, according to the last active function (Figure 5). In two cases, ACDA had switched off before frame −50.

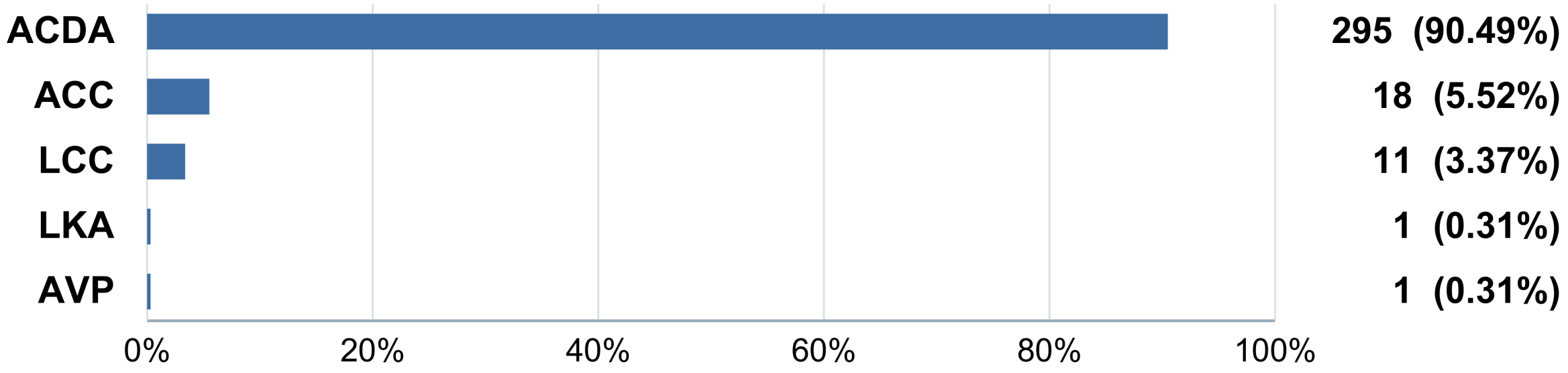

**Figure 5. Last active driver assistance function before first impact.**

The numbers on the right give the case count and percentage of all 326 crashes for each function. Each case appears once.

Navigation-assisted driving (ACDA) was the last active function in 295 cases (90.49%), followed by ACC in 18 and LCC in 11. LKA and AVP each accounted for one case.

Figure 6 links the scene semantics and vehicle motion time series for case ADAS_000028. On a controlled-access road, the ego vehicle struck the rear of a van that was slowing down. At frame −18, the brake pedal state changed from off to on at a displayed speed of 32 km/h. At frame −17, the driving mode changed from LCC to MD. At frame −12, AEB changed from off to on at 19 km/h. The displayed speed at first impact was 4 km/h.

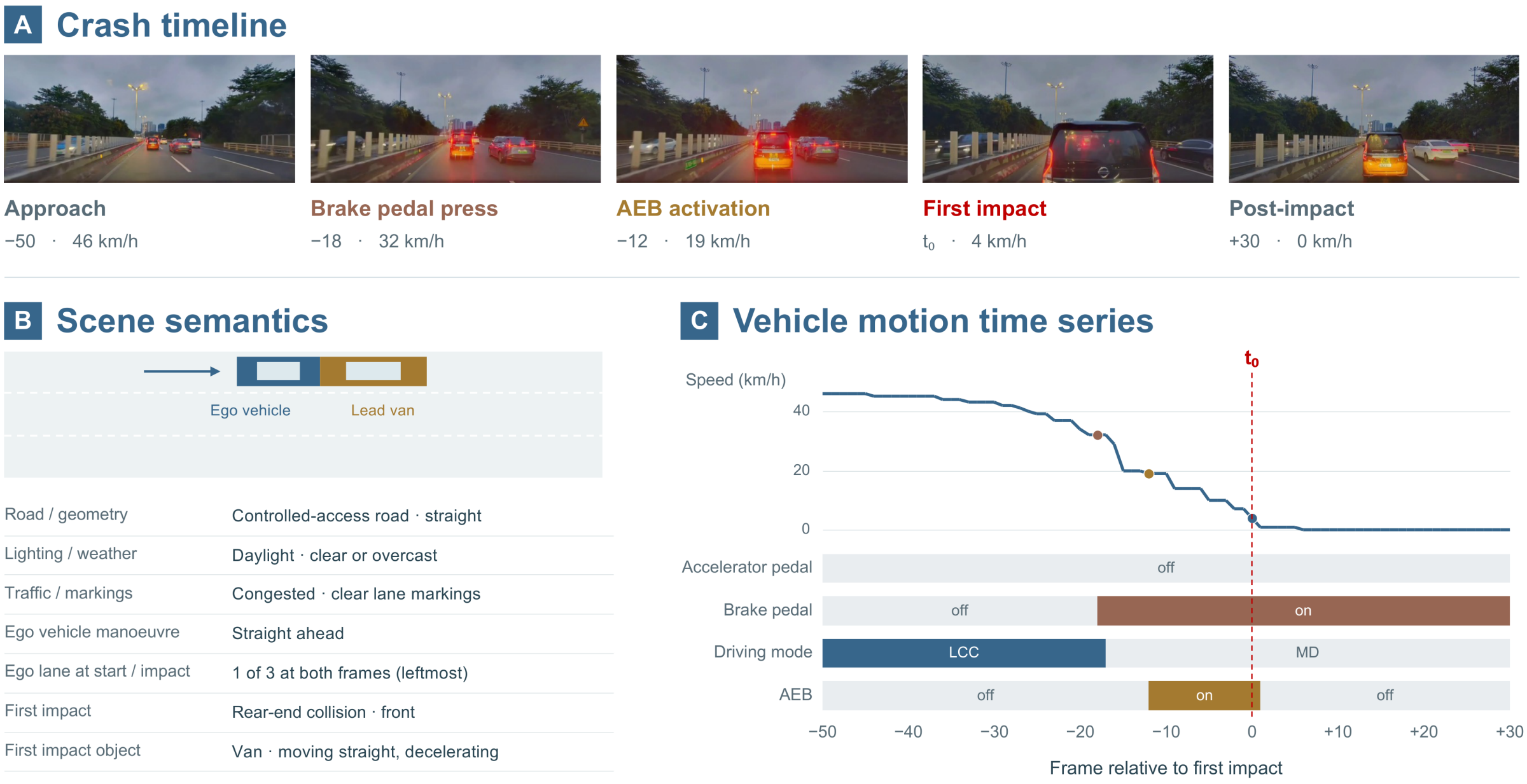

**Figure 6. Crash timeline, scene semantics and vehicle motion time series for case ADAS_000028.**

(A) Approach, brake pedal press, AEB activation, first impact and a post-impact frame. (B) Rear-end collision and selected scene semantics fields. (C) Vehicle speed, accelerator pedal state, brake pedal state, driving mode and AEB status. The dashed line marks first impact.

## 3.2 File structure

Each crash has a folder named with its case ID, which consists of ADAS_ followed by six digits. The folder contains two CSV files. Both filenames begin with the case ID (Figure 7).

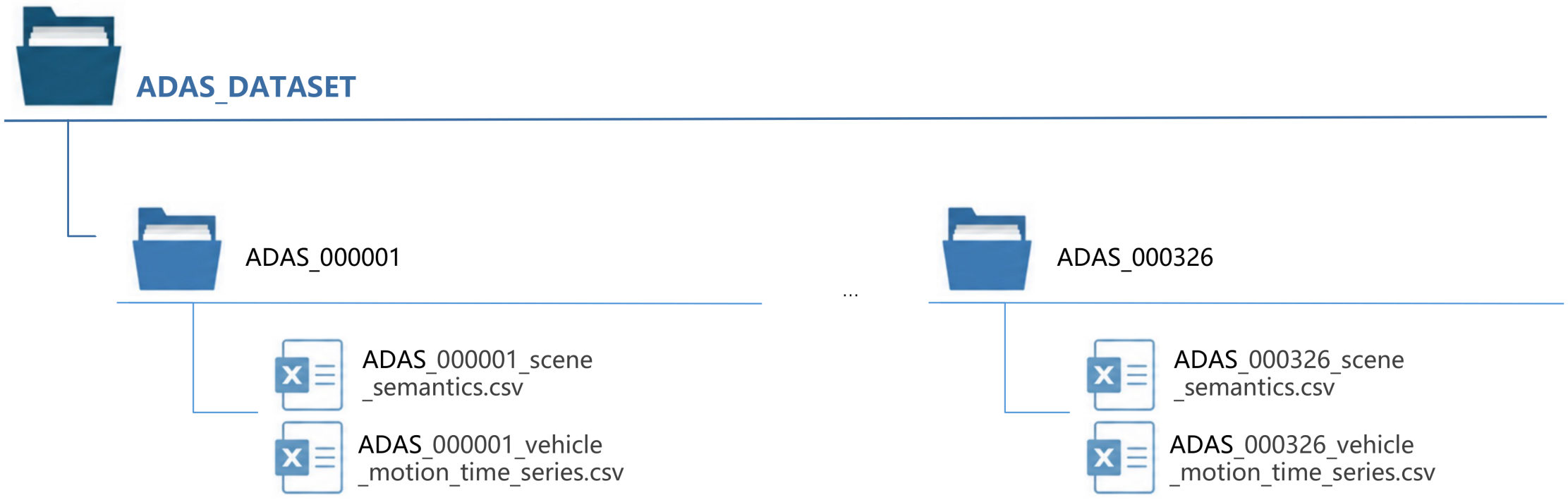

**Figure 7. Folder structure and filenames for the two CSV files in each case.**

The scene semantics file contains a single record with 18 fields, including the case ID, crash month, 15 scene semantics fields and free-text notes. The vehicle motion time series file contains one record per retained frame. Its six fields are the relative frame number, accelerator pedal state, brake pedal state, vehicle speed, driving mode and AEB status. Detailed field definitions and coding rules are provided in Table A1 and Table A2, respectively.

## 3.3 Data distributions

### (1) Scene semantics

Of the 326 crashes, 163 occurred in 2025 and 138 between January and May 2026 (Figure 8). Most crashes occurred on controlled-access roads (43.6%) or urban roads (42.6%). Straight road sections were the most common locations of first impact (62.6%), followed by ramps and merging or diverging areas (14.7%) and intersections (14.4%). Daylight and nighttime conditions with ambient lighting accounted for 57.1% and 33.7% of cases, respectively. The weather was clear or overcast in 92.0% of cases.

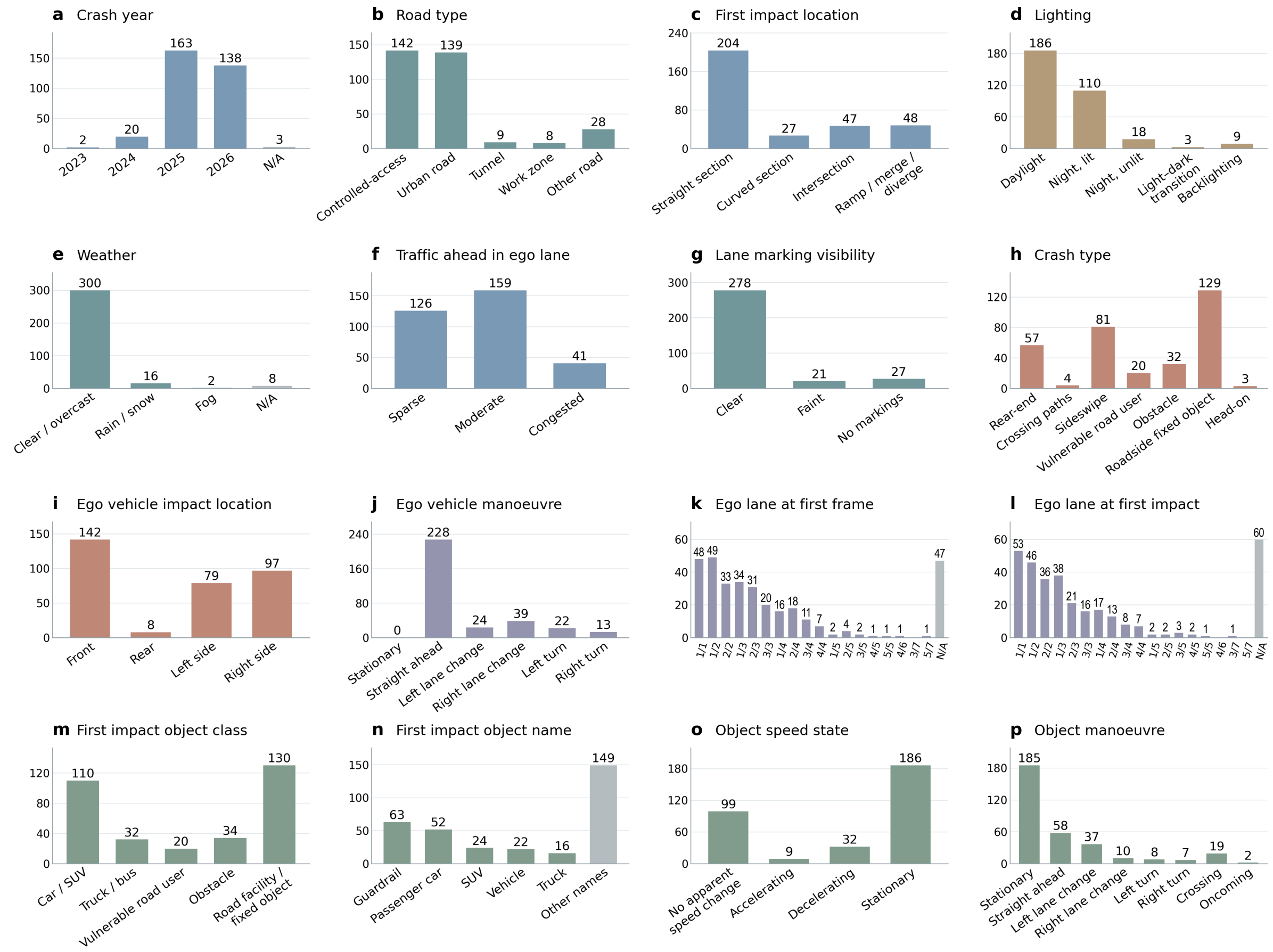

**Figure 8. Crash year and scene semantics for the 326 crashes.**

(a) Crash year. (b–g) Road and environmental conditions. (h, i) Crash type and ego vehicle impact location. (j–l) Ego vehicle manoeuvre and lane position. (m–p) Characteristics of the first impact object. Each case counts once per field. In (k, l), $i/n$ denotes lane $i$ from the left among $n$ lanes in the same direction. Panel (n) shows the five most common object names separately and groups the other 66 under “Other names” (149 cases).

Collisions with roadside fixed objects were the most common crash type (39.6%), followed by sideswipes (24.8%) and rear-end collisions (17.5%). Before first impact, 69.9% of ego vehicles were travelling straight ahead. The front was the most common impact location on the ego vehicle (43.6%). Guardrails (63 cases) and passenger cars (52 cases) were the most common first impact objects. Before first impact, 57.1% of these objects were stationary, and 30.4% were classified as moving at a constant speed.

### (2) Vehicle motion time series

The vehicle motion time series spans up to 50 frames before and 30 frames after first impact ($t_0$). Figure 9 presents the distribution of vehicle speed across these frames and the joint distributions of event timing and vehicle speed for four events: driver assistance disengagement, brake pedal press, accelerator pedal press and AEB activation.

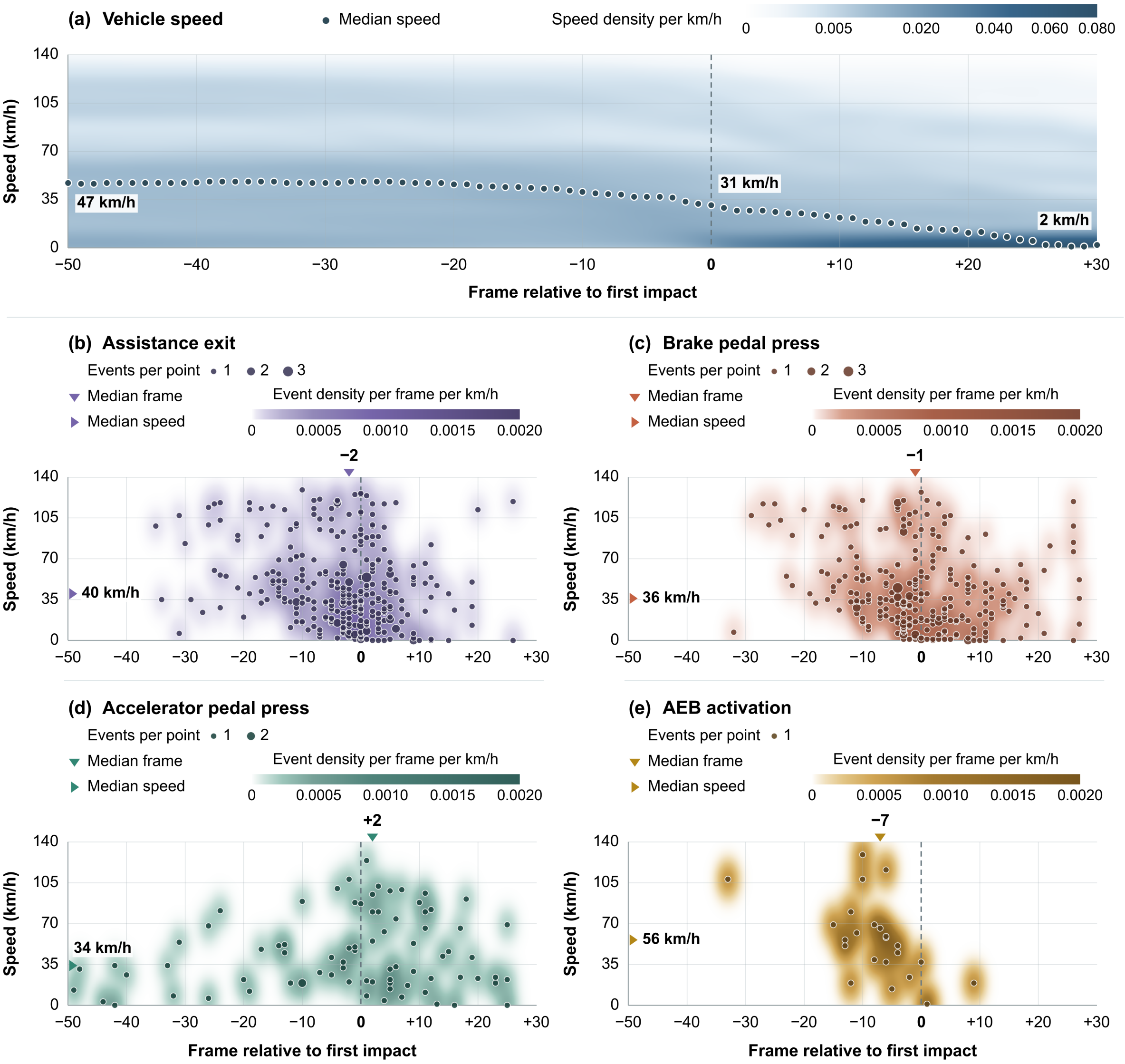

**Figure 9. Vehicle speed by frame and joint distributions of event timing and speed.**

(a) Speed density and median speed at each relative frame. (b–e) Joint distributions of event frame and speed for assistance exit, brake pedal press, accelerator pedal press and AEB activation, respectively. The dashed line marks first impact. Colour intensity indicates estimated probability density. Point size gives the number of events at the same frame and speed. Triangles mark the median frame and median speed. Gaussian kernel bandwidths were 1.2 frames along the frame axis and 6 km/h in (a) or 10 km/h in (b–e) along the speed axis.

Median vehicle speed remained between 46 and 48 km/h from $t_{-50}$ to $t_{-20}$, then decreased to 40.5 km/h at $t_{-10}$ and 31 km/h at first impact ($t_0$). At $t_0$, the 25th and 75th percentiles were 12.0 and 60.8 km/h, respectively. Median speed further decreased to 22 km/h at $t_{+10}$ and 2 km/h at $t_{+30}$. Due to differences in frame coverage and missing speed readings, valid speed records were available for 283, 326 and 217 cases at $t_{-50}$, $t_0$ and $t_{+30}$, respectively.

Driver assistance disengagement was defined as a transition from any driver assistance mode to manual driving (MD) between consecutive frames. A transition from off to on indicated a brake pedal press, an accelerator pedal press or AEB activation in the corresponding field.

Driver assistance disengagement was observed in 299 cases and brake pedal presses in 265 cases. Both events were concentrated around first impact. Between $t_{-10}$ and $t_{+10}$, 73.2% of driver assistance disengagements and 67.9% of brake pedal presses occurred. The median relative frames were $t_{-2}$ and $t_{-1}$, with corresponding median speeds of 40 and 36 km/h, respectively.

Accelerator pedal presses were observed in 79 cases, with a median relative frame of $t_{+2}$ and a median speed of 34 km/h. Among the 80 cases with available AEB status, AEB was activated in 23 cases (28.8%). Of these, 20 (87.0%) occurred before first impact. The median relative frame for AEB activation was $t_{-7}$, and the corresponding median speed was 56 km/h.

# 4 Technical Validation

## 4.1 Vehicle motion time series

### 4.1.1 Inter-reviewer agreement on vehicle states, speed and first impact

Two reviewers independently verified all sampled frames. Inter-reviewer agreement was assessed using their initial annotations before joint review. For each field, observed agreement was calculated as the proportion of valid paired annotations with identical values across all cases. Cohen’s κ was also calculated for the four categorical variables to account for agreement by chance (Table 4).

$$\kappa = \frac{p_o - p_e}{1 - p_e}, p_e = \sum_{c=1}^{C} p_{A,c} \, p_{B,c}.$$

Here, $p_{\mathrm{o}}$ denotes the observed agreement, and $p_{\mathrm{e}}$ denotes the expected agreement by chance. $p_{\mathrm{A,c}}$ and $p_{\mathrm{B,c}}$ represent the proportions of valid frames assigned to category $c$ by reviewers A and B, respectively. $C$ is the total number of categories. Driving mode was classified into six categories. Accelerator pedal, brake pedal and AEB states were treated as binary variables (on or off).

**Table 4. Frame-level agreement between reviewers on vehicle states.**

| Field | Paired frames | Matching frames | Observed agreement | Cohen’s κ |
| --- | --- | --- | --- | --- |
| Driving mode | 24,269 | 22,969 | 94.64% | 0.900 |
| Accelerator pedal | 24,269 | 24,060 | 99.14% | 0.925 |
| Brake pedal | 24,269 | 23,632 | 97.38% | 0.933 |
| AEB | 6,042 | 5,974 | 98.87% | 0.871 |

Observed agreement ranged from 94.64% to 99.14% across the four categorical variables, with Cohen’s κ values ranging from 0.871 to 0.933. AEB status was available in 6,042 frames from 80 cases. The remaining 18,227 frames were coded as N/A and excluded from the AEB assessment. For vehicle speed, the two reviewers agreed on the exact value in 91.05% of valid paired frames.

The two reviewers independently identified the same first impact frame ($t_0$) in 213 of the 326 cases (65.34%). Their selections differed by one frame in 76 cases (23.31%) and by two frames in 37 cases (11.35%). The difference did not exceed two frames in any case. All disagreements were resolved through joint review of the original videos.

### 4.1.2 Raw recognition rate and speed error

The raw recognition rate was evaluated by comparing the automated extraction results with the final manually verified records for each retained frame. The evaluation covered up to 81 frames per case, from $t_{-50}$ to $t_{+30}$. For shorter sequences, all available frames were included. Figure 3C compares the raw recognition rate with inter-reviewer agreement for the five vehicle motion time series variables.

For each variable, the raw recognition rate was calculated as the percentage of correctly recognised frames among all eligible frames across the 326 cases. A recognition result was considered correct only when it exactly matched the manually verified value. Missing or invalid recognition results were counted as failures whenever a verified value was available.

Raw recognition rates ranged from 74.65% to 83.18% across the five variables (Table 5). The brake pedal state had the highest recognition rate (83.18%), while vehicle speed had the lowest (74.65%). For vehicle speed, 27 frames without verified readings were excluded. For AEB, the automated extraction produced 4,637 correct readings across 62 cases. The remaining 1,405 eligible frames had no AEB output and were counted as recognition failures, resulting in a raw recognition rate of 76.75%.

**Table 5. Raw recognition rate and inter-reviewer agreement by field.**

| Field | Eligible frames[1] | Raw recognition rate | Inter-reviewer agreement |
| --- | --- | --- | --- |
| Accelerator pedal | 24,269 | 82.21% | 99.14% |
| Brake pedal | 24,269 | 83.18% | 97.38% |
| Driving mode | 24,269 | 79.07% | 94.64% |
| Vehicle speed | 24,242 | 74.65% | 91.05% |
| AEB | 6,042 | 76.75% | 98.87% |

[1] Eligible frames refer to raw recognition. Inter-reviewer agreement uses paired independent readings. For AEB, the raw recognition rate reflects both field availability and agreement with the reference.

The mean absolute error (MAE) was used to quantify the difference between OCR-derived vehicle speeds and manually verified displayed speeds. Only frames with a numerical speed value in both records were included. The MAE was calculated as follows:

$$\text{MAE} = \frac{1}{N_{\text{paired}}} \sum_{i=1}^{N_{\text{paired}}} | v_{i,\text{raw}} - v_{i,\text{ref}} |.$$

Here, $N_{\text{paired}}$ is the number of valid paired frames. $v_{\text{i,raw}}$ and $v_{\text{i,ref}}$ denote the OCR-derived and manually verified vehicle speeds for frame $i$, respectively. Both are expressed in km/h.

Across 23,847 valid paired frames, the MAE of vehicle speed recognition was 5.02 km/h. This value represents the average absolute difference between OCR-derived speeds and manually verified displayed speeds.

## 4.2 Scene semantics

Two reviewers independently assessed 15 scene semantics fields for each of the 326 crashes, yielding 4,890 paired annotations. Before joint review, 4,284 annotations matched, with an overall agreement of 87.61% (Table 6). Agreement was highest for weather conditions (98.77%) and lowest for the speed state of the first impact object (77.61%). Short video sequences and a lack of fixed reference points made it difficult to distinguish changes in the speed of the ego vehicle from those of the first impact object.

**Table 6. Inter-reviewer agreement on crash date and the 15 scene semantics fields.**

| No. | Field | Paired cases | Matching cases | Observed agreement |
| --- | --- | --- | --- | --- |
| 1 | Crash date (checked separately) | 326 | 317 | 97.24% |
| 2 | Road type | 326 | 273 | 83.74% |
| 3 | First impact location | 326 | 266 | 81.60% |
| 4 | Lighting | 326 | 321 | 98.47% |
| 5 | Weather | 326 | 322 | 98.77% |
| 6 | Traffic ahead in ego lane | 326 | 286 | 87.73% |
| 7 | Lane marking visibility | 326 | 277 | 84.97% |
| 8 | Crash type | 326 | 301 | 92.33% |
| 9 | Ego vehicle impact location | 326 | 264 | 80.98% |
| 10 | Ego vehicle manoeuvre | 326 | 279 | 85.58% |
| 11 | Ego lane at first frame | 326 | 295 | 90.49% |
| 12 | Ego lane at first impact | 326 | 275 | 84.36% |
| 13 | First impact object class | 326 | 302 | 92.64% |
| 14 | First impact object name | 326 | 292 | 89.57% |
| 15 | Object speed state | 326 | 253 | 77.61% |
| 16 | Object manoeuvre | 326 | 278 | 85.28% |

The full crash date was assessed separately using the original records. The two reviewers agreed in 317 of the 326 cases (97.24%), including cases where both recorded N/A. Crash date was excluded from the overall agreement calculation for the 15 scene semantics fields. To reduce the risk of re-identification, only the year and month are provided in the published dataset.

# 5 Usage Notes

A key application of this dataset is to investigate human–vehicle interactions before crashes and their relationship with potential crash contributing factors. Vehicle speed, driving mode, pedal states and available AEB status were extracted directly from the vehicle’s on-screen display, without estimating these variables from vehicle trajectories. By combining scene semantics and vehicle motion time series, researchers can reconstruct the sequence of driver actions and system responses before first impact. This allows researchers to examine how driver assistance disengagement, driver intervention timing and AEB activation relate to different crash scenarios. The dataset can also support crash reconstruction, risk modelling and simulation-based safety assessments. The recorded vehicle states and driver inputs can be used to develop and calibrate simulation models and reproduce real-world crash scenarios.

The dataset has several limitations. All cases were collected from publicly available videos, which may introduce selection bias. The distribution of crash types and driver assistance functions may therefore differ from that of the wider vehicle population. In addition, the dataset does not contain driving exposure data, such as the total distance travelled under each driver assistance mode. It cannot be directly used to estimate crash rates or compare the safety performance of different driver assistance functions.

# 6 Data Availability

A sample case (ADAS_000028) is publicly available on Figshare (https://doi.org/10.6084/m9.figshare.35366347). It includes scene semantics and vehicle motion time series data in CSV format, along with a README file and a data dictionary. The complete dataset covering all 326 crashes is available upon reasonable request by contacting Yijun Zhang (yolozyj@gmail.com). All records have been anonymised to protect personal privacy. The original videos are excluded due to privacy and copyright considerations.

# 7 Code Availability

Data extraction and processing were performed using established methods and publicly available software tools, as described in the Methods section. The custom scripts used to implement these procedures are not publicly available. No specialised software or custom code is required to access or analyse the published dataset.

# 8 Acknowledgements

The authors thank all those who contributed to video screening, data annotation and manual verification.

# 9 Funding

This work was supported by the National Natural Science Foundation of China (52372341, 52502427), the Open Research Project of the National Engineering Research Center for Road Traffic Safety Control Technology (2025GCZXK-FKT09A), and the China Scholarship Council (202506950128).

# 10 Author Contributions

**Yijun Zhang:** Methodology, Data curation, Writing – original draft, Visualization. **Hui Zhang:** Resources, Supervision, Funding acquisition. **James Haworth:** Writing – review & editing, Supervision. **Zhenfeng Ma:** Methodology, Formal analysis. **Zhen Gu:** Investigation, Visualization. **Yitai Cheng:** Methodology, Writing – review & editing, Supervision. **Kai Tian:** Conceptualization, Resources, Supervision, Funding acquisition.

# 11 Competing Interests

The authors declare no competing interests.

# Appendix A. Field definitions and coding rules

## A.1 Case information and scene semantics

The scene semantics file for each crash contains two case information fields, 15 scene semantics fields and a notes field (Table A1). Each field has its own codes. The same number may have different meanings in different fields. N/A indicates that a field does not apply or that the available evidence is insufficient, as specified below.

**Table A1. Definitions and codes for case information, scene semantics and notes.**

| No. | Field | Definition | Values and coding rules |
| --- | --- | --- | --- |
| 1 | Case ID | Unique identifier for each crash | **ADAS_** followed by six digits, e.g. ADAS_000028. The folder name and both CSV filenames share this ID, which links the scene semantics and vehicle motion time series. |
| 2 | Crash month | Year and month of the crash | **YYYY-MM** for a verified year and month, e.g. 2026-05. The day is omitted to reduce the risk of identification. **N/A** if the year or month cannot be verified. |
| 3 | Road type | Road environment at first impact | **1** Controlled-access road, such as a motorway or urban expressway. **2** Urban road with at-grade junctions or direct access to roadside properties. **3** Tunnel, including its entrance and exit. **4** Work zone where construction restricts or diverts traffic. **5** Other road, such as a rural or internal access road. |
| 4 | First impact location | Road layout at the point of first contact | **1** Straight road section. **2** Curved road section. **3** At-grade intersection, including crossroads and T-junctions. **4** Ramp, merge or diverge area. This includes straight ramps. Codes 1 and 2 apply outside areas covered by codes 3 and 4. |
| 5 | Lighting | Lighting around first impact | **1** Daylight, including overcast conditions, without strong backlighting. **2** Night with ambient lighting from street lights or buildings. **3** Night without ambient lighting. Vehicle lights may be visible. **4** Rapid transition from light to dark or vice versa. **5** Backlighting that obscures the road or road users. |
| 6 | Weather | Weather visible at first impact | **1** Clear or overcast, with no visible rain, snow or fog. **2** Visible rain or snow. A wet road alone is insufficient. **3** Fog that reduces visibility at a distance. **N/A** if outdoor weather does not apply, as inside a tunnel. |
| 7 | Traffic ahead in ego lane | Same-direction traffic ahead in the ego vehicle’s lane before first impact | **1** Sparse. The lane ahead is clearly visible and contains no vehicles travelling in the same direction. **2** Moderate. Vehicles are visible ahead without a queue. **3** Congested. Vehicles form a slow-moving or stationary queue. |
| 8 | Lane marking visibility | Presence and visibility of lane markings | **1** Clear. Lane boundaries are distinct. **2** Faint. Markings are present but blurred, low in contrast or partly unclear. **3** No markings. Use this code only if the road is visibly unmarked. Obstruction, glare or poor image quality alone is insufficient. |

| No. | Field | Definition | Values and coding rules |
|---|---|---|---|
| 9 | Crash type | Crash configuration or object involved at first impact | **1** Rear-end collision. The ego vehicle hits another vehicle from behind or is hit from behind. **2** Crossing-path collision. One party crosses the other’s path. **3** Sideswipe. Lateral contact during parallel travel, a lane change, merging or a same-direction turn. **4** Collision with a vulnerable road user. **5** Collision with an obstacle. **6** Collision with a road facility or roadside fixed object. **7** Head-on collision. Oncoming vehicles make frontal contact. |
| 10 | Ego vehicle impact location | Part of the ego vehicle that first contacts the object | **1** Front. **2** Rear. **3** Left side. **4** Right side. Use the ego vehicle’s left and right. |
| 11 | Ego vehicle manoeuvre | Main manoeuvre of the ego vehicle before first impact | **1** Stationary. **2** Straight ahead, including following the same lane through a bend. **3** Left lane change. **4** Right lane change. **5** Left turn. **6** Right turn. Lane changes are into adjacent lanes. Turns change the direction of travel. |
| 12 | Ego lane at first frame | Ego vehicle’s lane in the first retained frame | $i/n$ denotes lane $i$ from the left among $n$ lanes in the same direction. For example, 2/3 means the second of three lanes. **N/A** if no lane group is defined or either value is unclear. |
| 13 | Ego lane at first impact | Ego vehicle’s lane at first impact ($t_0$) | $i/n$. Count as in row 12 on the branch where first impact occurs. Use 1/1 on a single-lane ramp. **N/A** if no lane group is defined or either value is unclear. |
| 14 | First impact object class | Category of the first impact object | **1** Car or SUV, including other passenger vehicles. **2** Truck or bus, including goods vans and coaches. **3** Vulnerable road user, such as a pedestrian or cyclist. **4** Obstacle. An animal or object that is not part of the road and obstructs travel. Include fallen facilities that block traffic and no longer function. **5** Road facility or roadside fixed object. Includes road features and traffic control devices in normal use. |
| 15 | First impact object name | Name of the first impact object | Free text. Name the object shown, e.g. passenger car or guardrail. |
| 16 | Object speed state | Object speed state just before contact | **1** Constant speed. The object is moving with no clear acceleration or deceleration in successive frames. **2** Accelerating. Its speed increases. **3** Decelerating. Its speed decreases. A narrowing gap alone is insufficient. **4** Stationary. The object has stopped or remained in place. |
| 17 | Object manoeuvre | Object’s main manoeuvre before contact | **1** Stationary. **2** Straight ahead. **3** Left lane change. **4** Right lane change. **5** Left turn. **6** Right turn. **7** Crossing the ego vehicle’s path from one side. **8** Oncoming. The object approaches from the opposite direction. Judge left and right from the object’s direction of travel. |
| 18 | Notes | Additional observations from the video | Free text on the crash sequence, interactions or observed disengagement before the first retained frame. Omit identifying details. |

## A.2 Vehicle motion time series

Each retained frame corresponds to one row with six fields (Table A2). Relative_Frame uniquely identifies each row within a case. It counts sampled frames relative to first impact, allowing comparisons across cases.

**Table A2. Field definitions and coding rules for the vehicle motion time series.**

| Field name | Definition | Values and coding rules |
| --- | --- | --- |
| Relative_Frame | Frame position relative to first impact | **t0** marks first impact. Negative offsets (**t-50** to **t-1**) count sampled frames before first impact. Positive offsets (**t+1** to **t+30**) count those after it. The range depends on the frames available for each case. |
| accelerator_pedal | Accelerator pedal state | **on** if the display shows the accelerator pedal as pressed. **off** if it shows the pedal as released. |
| brake_pedal | Brake pedal state | **on** if the display shows the brake pedal as pressed. **off** if it shows the pedal as released. |
| Speed | Displayed vehicle speed (km/h) | The manually verified speed shown on the vehicle display. A hyphen (**-**) indicates a missing reading. **0** indicates a displayed speed of zero. |
| driving mode | Driving mode shown on the display | **ACDA** Navigation-assisted driving (a common code across brands). **ACC** Adaptive cruise control. **LCC** Lane centring control. **LKA** Lane keeping assist. **AVP** Automated valet parking. **MD** Manual driving. |
| AEB (optional) | Automatic emergency braking status | **on** if the AEB icon indicates activation. **off** if it indicates that AEB is inactive. **N/A** if the video has no AEB status icon. |

In case ADAS_000028, AEB changed from off at t-13 to on at t-12 (Figure 6). At t-12, the displayed speed was 19 km/h and the driving mode was MD. The brake pedal was pressed and the accelerator pedal was released.